\documentclass[letterpaper]{article} % DO NOT CHANGE THIS
\usepackage{aaai2027}  % DO NOT CHANGE THIS
\usepackage[hyphens]{url}  % DO NOT CHANGE THIS
\usepackage{graphicx} % DO NOT CHANGE THIS
\usepackage{natbib}  % DO NOT CHANGE THIS AND DO NOT ADD ANY OPTIONS TO IT
\usepackage{caption} % DO NOT CHANGE THIS AND DO NOT ADD ANY OPTIONS TO IT
\usepackage{algorithm}
\usepackage{algorithmic}

\usepackage{bm}  % For bold math
\usepackage{xcolor}  % For textcolor
\usepackage{amsmath, amssymb}  % For math symbols
\usepackage{subcaption}

\usepackage{newfloat}
\usepackage{listings}
\DeclareCaptionStyle{ruled}{labelfont=normalfont,labelsep=colon,strut=off} % DO NOT CHANGE THIS
\floatstyle{ruled}
\newfloat{listing}{tb}{lst}{}
\floatname{listing}{Listing}

\usepackage{booktabs}

\title{InstantProtect: Zero-Shot Facial Privacy Protection via Identity-Anchored Dual Guidance}
\author {
    Dong Han\textsuperscript{\rm 1,\rm 2}, Yong Li\textsuperscript{\rm 1}\thanks{Corresponding author.}, Joachim Denzler\textsuperscript{\rm 2} 
}
\affiliations {
    \textsuperscript{\rm 1}Huawei Heisenberg Research Center, Huawei Technologies Düsseldorf GmbH, Germany\\
    \textsuperscript{\rm 2}Computer Vision Group, Friedrich Schiller University Jena, Germany\\
    \{dong.han2, yong.li1\}@huawei.com, \{dong.han, joachim.denzler\}@uni-jena.de
}

\begin{document}

\maketitle

\begin{abstract}
Facial Recognition (FR) technology is widely used in large-scale image retrieval systems, 
which allow users to upload facial photos and retrieve a vast amount of online contents related to that individual. 
This technology not only infers identity but may also expose users' digital footprints (such as social media activities, private photos, and news reports), 
thereby raising serious privacy concerns. 
In this context, the existing anti-facial recognition methods 
aim to protect user privacy by modifying facial images to prevent malicious retrieval and recognition.
To further address this challenge, we introduce InstantProtect, a training-free method that is designed to protect facial privacy from FR systems. 
InstantProtect mainly consists of two components.
Latent ID-Shifting Guidance (LISG) generates robust adversarial samples with target identity by manipulating 
the diffusion process of a latent diffusion model. 
Besides, Structural Masked Attention Guidance (S-MAG) introduces additional 
guidance ensuring the preservation of visual fidelity of initial identity to maintain overall appearance. By leveraging both guidance mechanisms, InstantProtect effectively shields an individual's identity against the unauthorized FRs while maintaining high image fidelity. 
Our experiments demonstrate that InstantProtect achieves competitive protection performance with transferability across various FRs, flexibility in impersonation of arbitrary identity and 
high-speed image generation compared with the state-of-the-arts. 
All images used in this work are from public datasets.
\end{abstract}

\section{Introduction}
\label{sec:intro}

\begin{figure*}[tb!]
    \centering
    \includegraphics[scale=0.36]{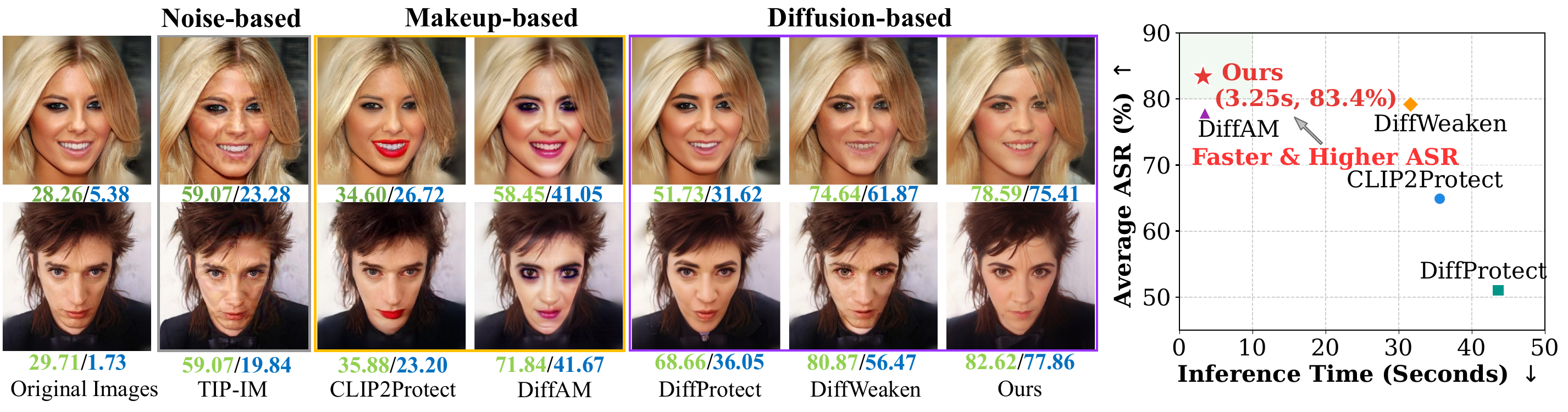}
    \caption{Visualizations of the protected face images by different facial privacy protection methods (left). The green and blue values below each image indicate confidence scores returned by commercial APIs, i.e., Face$++$ and Tencent. InstantProtect significantly outperforms SOTA makeup-based and diffusion-based methods by achieving the highest average Attack Success Rate (ASR) while requiring the lowest inference time (3.25s) (right). See the target image in Figure~\ref{fig:instantprotect}.}
    \label{fig:combined_teaser}
\end{figure*}

The rapid growth of deep neural networks drives the widespread use of face recognition (FR) technology across various domains, ranging from biometrics to mass surveillance. Concurrently, the rise of social media platforms has resulted in billions of personal images being public. This creates serious privacy risks as unauthorized third parties can readily gather and analyze these images to track users' activities and identities without their authorization \cite{besmer2010moving, ilia2015face}. It is vital to mitigate privacy issues and prevent the large-scale personal information extraction. 
 
Early efforts in facial privacy protection are primarily noise-based methods \cite{PGD,MI-FGSM,TI-DIM,TIP-IM}, 
which introduce adversarial perturbations to evade FR systems but typically generate random noise patterns that are highly perceptible to the human eye. 

Makeup-based methods have been proposed to generate synthesized makeup as an adversarial perturbation
to improve visual quality. Adv-Makeup \cite{Adv-Makeup} and AMT-GAN \cite{AMT-GAN} leverage Generative Adversarial Networks (GANs) \cite{gans}
to transfer makeup styles from reference images to unprotected face images. 
Nevertheless, GAN-based methods often result in unanticipated makeup artifacts, struggle to preserve non-makeup elements (e.g., background), and typically exhibit low transferability against black-box commercial FR systems. 
CLIP2Protect \cite{clip2protect} searches for adversarial latent codes within the low-dimensional manifold of pre-trained generative models via text-guided makeup prompts.
Later, DiffAM \cite{DiffAM} introduces a two-stage diffusion for makeup removal and adversarial makeup transfer.

Recently, diffusion models' superior generating capabilities inspire diffusion-based solutions for protecting facial privacy. 
DiffProtect \cite{DiffProtect} utilizes a diffusion autoencoder to inject semantically meaningful perturbations into the latent space. 
However, this approach is fundamentally hindered by the diffusion purification effect, i.e., the reverse diffusion process naturally removes high-frequency adversarial modifications as noise, 
thereby severely limiting the protection performance.  
A recent framework \cite{DiffWeaken} learns unconditional embeddings as null-text guidance during the reverse diffusion process. 
This approach intentionally weakens the purification effect to preserve adversarial identity alterations, 
ultimately achieving high protection capability and visual fidelity. For simplicity, we denote this method as DiffWeaken.  

However, existing approaches still have limitations that restrict their practical application.
Makeup-based methods often require retraining the entire model whereas modern diffusion-based methods require embedding learning or optimization. 
Additionally, these methods necessitate retraining or optimization for each new target identity.
Moreover, these methods often take significantly long time during the inference, as shown in Figure \ref{fig:combined_teaser}.

To address above limitations, 
we propose InstantProtect, a training-free method based on the dual-guidance mechanism to efficiently protect facial privacy via a diffusion model.
The overall pipeline of InstantProtect is shown in Figure \ref{fig:instantprotect}.
InstantProtect starts reverse diffusion from a partially noised source latent and employs cross-identity conditioning that combines source visual information with a target face embedding.
It then introduces two inference-time guidance mechanisms. 
Latent ID-Shifting Guidance (LISG) 
steers generation away from the initial latent manifold and maps facial attributes towards the target identity, while Structural Masked Attention Guidance (S-MAG) enforces geometric consistency of identity-critical facial masks from initial identity by correcting against structure-degraded predictions. Our main contributions are summarized as follows:
\begin{itemize}
    \item We introduce InstantProtect, a training-free framework that supports targeted facial privacy protection without per-identity training.  
    \item We develop a dual-guidance scheme for targeted identity shifting and initial facial structure preservation. 
    \item Compared with other state-of-the-art (SOTA) methods, InstantProtect achieves competitive performance in terms of attack success rate and inference speed.
\end{itemize}

\section{Related Work}

\subsection{Privacy Attacks on Face Recognition}

\textbf{Noise-based Methods.}
In facial privacy protection, Projected Gradient Descent (PGD) \cite{PGD} serves as a robust iterative baseline for synthesizing adversarial perturbations to deceive FR systems. Building upon this foundation, the Momentum Iterative Fast Gradient Sign Method (MI-FGSM) \cite{MI-FGSM} integrates a momentum term into the optimization process, 
thereby significantly enhancing the transferability of the privacy protection across diverse, unseen architectures.
Further evolutions include the Translation-Invariant Diverse Input Method (TI-DIM) \cite{TI-DIM}
and Translation-Invariant Patch Input Method (TIP-IM) \cite{TIP-IM}. 
These advanced techniques leverage translation invariance and input diversity to ensure that 
the adversarial mask retains its efficacy even in strictly ``black-box'' scenarios, 
where the parameters and architecture of the target recognition model are entirely unknown.

\textbf{Makeup-based Methods.}
Instead of generating random noise, makeup-based methods universally apply ``digital makeup'' 
to trick FR systems while preserving visual naturalness. 
Specifically, Adv-Makeup \cite{Adv-Makeup} concentrates on the orbital region, 
employing a GAN-based makeup generation module and meta-learning to 
synthesize adversarial attacks
that are applicable to both digital and physical scenarios. 
Similarly, AMT-GAN \cite{AMT-GAN} introduces a novel regularization module to 
transfer makeup styles from reference images, 
which specifically addresses the conflict between adversarial perturbations and visual stability.
CLIP2Protect \cite{clip2protect} executes an adversarial latent search within the low-dimensional manifold of a pre-trained generative model, such as StyleGAN, utilizing text prompts to guide the makeup generation for obfuscation. 
Finally, DiffAM \cite{DiffAM} leverages diffusion models through a two-stage process comprising text-guided makeup removal and image-guided makeup transfer. This approach achieves superior visual quality and black-box transferability compared to prior GAN-based approaches.

\textbf{Diffusion-based Methods.}
DiffProtect \cite{DiffProtect}, DiffPrivate \cite{DiffPrivate}, 
and DiffWeaken \cite{DiffWeaken} leverage the generative capabilities of diffusion models 
to synthesize adversarial examples that circumvent recognition systems 
while maintaining high visual quality. 
Specifically, DiffProtect utilizes a diffusion autoencoder 
to inject semantically meaningful perturbations into the latent space. 
This process aims to synthesize images that exhibit superior visual naturalness compared to images generated by traditional noise-based methods. 
DiffPrivate provides two distinct modes: 
an edit-based mode for targeted impersonation and a perturb-based mode for wide protection. 
Finally, DiffWeaken attempts to directly address the limitations of prior diffusion-based methods by learning unconditional embeddings to specifically weaken the purification effect that frequently removes adversarial perturbations. 

\begin{figure*}[t!]
    \centering
    \includegraphics[scale=0.48]{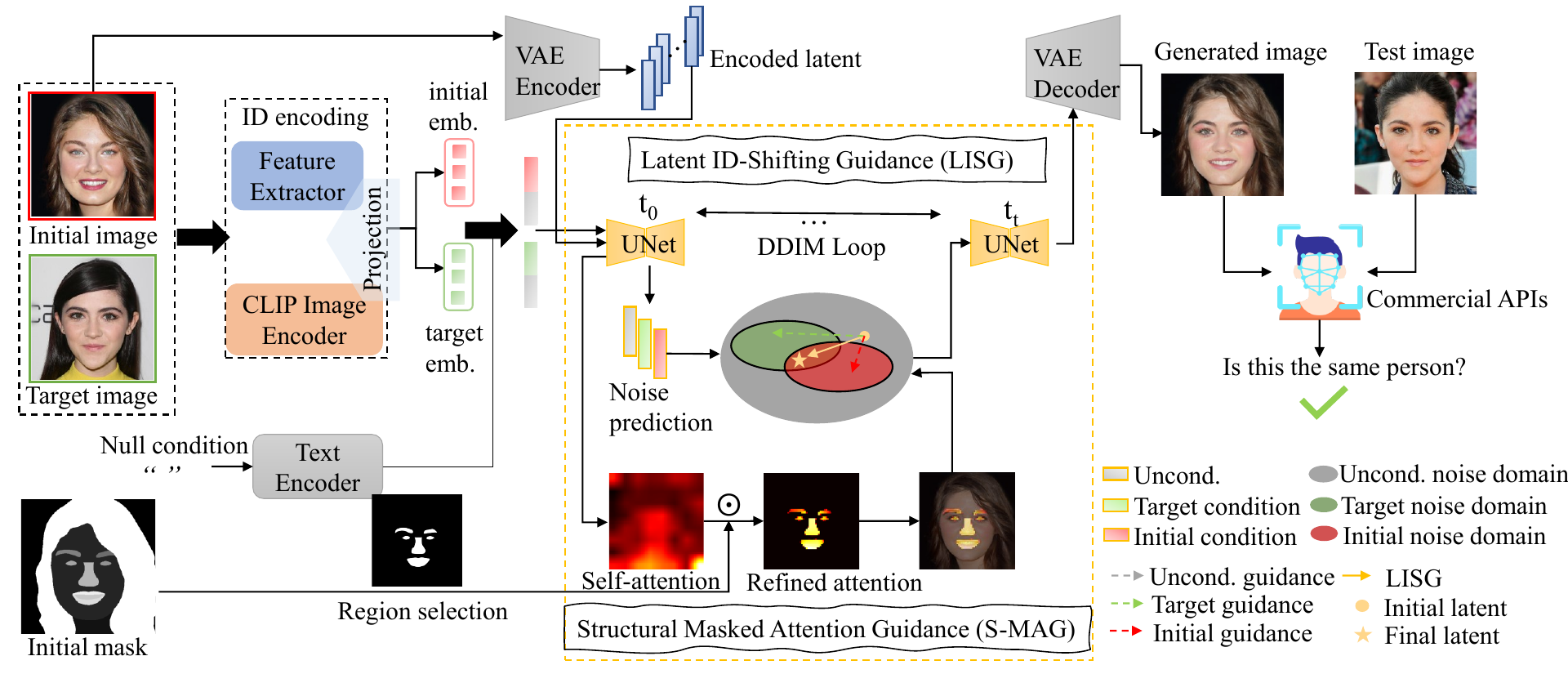}
    \caption{
    Overview of InstantProtect.
    InstantProtect enables facial privacy protection via a dual-guidance mechanism that operates during the DDIM sampling process: 
    LISG gradually steers generation away from the initial latent manifold while shifting to target identity. 
    S-MAG improves geometric consistency of identity-critical facial attributes via self-attention regulation. 
    }
    \label{fig:instantprotect}
\end{figure*}

\section{Preliminaries}
\label{sec:preliminaries}

\subsection{Diffusion Models}
Diffusion models learn to iteratively reverse a Gaussian distribution $\mathcal{N}(0, \mathbf{I})$
to produce samples of a data distribution $q(\mathbf{x}_0)$.
Specifically, image generation starts from the random noise $\boldsymbol{\epsilon}$ and 
noise estimator $\boldsymbol{\epsilon}_\theta$ of diffusion models gradually denoises it
with the predicted noise.
The training objective can be written as: 
\begin{equation}
    \mathbb{E}_{x_0, \epsilon \sim \mathcal{N}(0,I), t} \left\| \epsilon - \epsilon_\theta(x_t, t, \mathbf{c}) \right\|_2^2, 
\end{equation}

where $\mathbf{c}$ denotes the text condition.
After training, diffusion models can generate images $\mathbf{x}_0$. Normally, diffusion models operate in the latent space, a latent embedding $\mathbf{z}_0$ is encoded by an image encoder with $\mathbf{z}_0 = \mathcal{E}(\mathbf{x}_0)$
and final image can be reconstructed via an image decoder with $\mathbf{x}_0 = \mathcal{D}(z_0)$

\textbf{Classifier-Free Guidance (CFG).} CFG \cite{CFG} improves text-guided generation by combining conditional and unconditional predictions during inference to amplify the impact of text. 
Given a text embedding $\mathbf{c}$ and an empty text embedding $\varnothing$, the CFG noise prediction is formulated as:
\small{
\begin{equation}
    \tilde{\boldsymbol{\epsilon}}_\theta(\mathbf{z}_t, t, \mathbf{c}) = \boldsymbol{\epsilon}_\theta(\mathbf{z}_t, t, \varnothing) + w \cdot \left(\boldsymbol{\epsilon}_\theta(\mathbf{z}_t, t, \mathbf{c}) - \boldsymbol{\epsilon}_\theta(\mathbf{z}_t, t, \varnothing)\right),
\end{equation}
}
where $w > 1$ is the guidance scale parameter representing the strength of CFG.

\subsection{Image-to-Image Translation}\label{subsec:i2i}
Image-to-Image (I2I) diffusion \cite{sdedit} allows editing existing images by initializing the reverse process from a partially noised version of the source image $\mathbf{x}_{\text{src}}$ rather than pure Gaussian noise. 
Given strength parameter $\lambda \in [0,1]$, 
the process starts at time step $t_\lambda = \lambda T$ with:
\begin{equation}
    \mathbf{z}_{t_\lambda} = \sqrt{\bar{\alpha}_{t_\lambda}}\mathcal{E}(\mathbf{x}_{\text{src}}) + \sqrt{1-\bar{\alpha}_{t_\lambda}}\boldsymbol{\epsilon}, \quad \boldsymbol{\epsilon} \sim \mathcal{N}(\mathbf{0}, \mathbf{I}),
\end{equation}

where $\sqrt{\bar{\alpha}}$ is the noise scaling factor of Denoising Diffusion Implicit Model (DDIM) \cite{DDIM} scheduler, which indicates how much noise is added at each timestep. 
In the remaining $t_\lambda$ denoising steps, generation is guided to align with 
the text conditioning $\mathbf{c}$ while preserving semantic structure from $\mathbf{x}_{\text{src}}$.
In our work, we initialize the latent from initial face image to provide an instant identity binding to speed up generating process.

\section{Methodology}
\label{sec:method}

\subsection{Design Objective and Overview}
Facial privacy attacks are commonly categorized as dodging attacks, which prevent correct recognition, and impersonation attacks, which cause an image to be recognized as a target identity. We focus on targeted impersonation as a way of protecting facial privacy
in our work. 
Given a private source image $\mathbf{x}_i$ and a target image $\mathbf{x}_t$, our goal is to generate a protected image $\mathbf{x}_g$ that is recognized by an FR system $\mathcal{F}(\cdot)$ as the target identity while remaining visually similar to $\mathbf{x}_i$. 
We formulate this objective as training-free diffusion-based image editing with identity guidance.
However, this objective creates an inherent conflict: strong target-identity
conditioning improves impersonation but may overwrite
source-specific appearance and facial structure, whereas strong source
conditioning preserves visual fidelity but can inhibit identity shifting.
We propose InstantProtect to address this issue through source-anchored latent
initialization and cross-identity facial conditioning. The former provides
a source-derived starting point for reverse diffusion, while the latter
combines source appearance cues with target identity information. LISG and
S-MAG subsequently operate on these representations to control identity
shifting and structural preservation during inference.

\textbf{Identity-Anchored Latent Initialization.}
Unlike prior diffusion-based protection methods that rely on standard text-to-image generation, our reverse diffusion process begins with the latent that initialized from an initial face $\mathbf{x}_i$ encoded by a VAE encoder to establish a identity prior.
Depending on strength $\lambda \in [0,1]$, the initialized latent $\mathbf{z}_{t_\lambda} $ is partially noised by adding random Gaussian noise \cite{sdedit}. 
This initialization preserves spatial and appearance correspondence with
$\mathbf{x}_i$ while retaining sufficient flexibility for target-identity
editing. It therefore provides the source-anchored starting point for the subsequent guidance process.

\textbf{Cross-Identity Facial Conditioning.}
By leveraging the identity-preservation generation capability of face generative model \cite{ipadapter}, we encode both initial and target face images   
via encoder to generate image prompt conditions $\mathbf{c}_i$ and $\mathbf{c}_t$ respectively, which capture fine-grained facial features 
from both identities, see in Figure \ref{fig:instantprotect}. 
Therefore, the goal is to guide the diffusion generation based on the facial condition 
$\mathbf{C} = [\mathbf{c}_{\text{null}}, \mathbf{c}_t, \mathbf{c}_i]$. 
The unconditional condition
$\mathbf{c}_{\mathrm{null}}$ 
combines the unconditional text and image-prompt
embeddings and serves as the reference branch for
CFG guidance.

\subsection{Latent ID-Shifting Guidance (LISG)}
To protect initial face image without introducing significant noticeable visual changes, 
we introduce LISG to shift the initial identity toward target identity. Similar to CFG, we modify the generative process by utilizing facial condition $\mathbf{C}$ 
to generate target identity in generated images starting from the initial identity-anchored latent $\mathbf{z}_{t_\lambda}$.
During reverse diffusion, the latent $\mathbf{z}_t$ at the
current timestep, initialized from $\mathbf{z}_{t_\lambda}$ is progressively updated.
Therefore, the initial noise prediction is formulated as:

\small{
\begin{equation}
\epsilon_{\mathrm{base}}^t(\mathbf{C})
=
\epsilon_{\theta}(\mathbf{z}_t,t,\mathbf{c}_t)
+
w
\left(
\epsilon_{\theta}(\mathbf{z}_t,t,\mathbf{c}_i)
-
\epsilon_{\theta}(\mathbf{z}_t,t,\mathbf{c}_{\text{null}})
\right),
\end{equation}
}

As $\mathbf{z}_{t_\lambda}$ incorporates information from initial identity, the initialized latent is close to initial noise domain  
depending on the choice of strength $\lambda$ as depicted in Figure \ref{fig:instantprotect}. 
It is a necessary step to capture initial facial features in the early stage. 
Furthermore, we define the additional target guidance direction 
$\Delta\epsilon_{\mathrm{tar}}^t$
= $\epsilon_{\theta}(\mathbf{z}_{t}, t,\mathbf{c}_t)  - \epsilon_{\theta }(\mathbf{z}_{t}, t, \mathbf{c}_{\text{null}})$
to guide the overall prediction towards the target identity. 

\textbf{ID-Shifting Balance.}
Previous concept erasure method \cite{sld} utilizes
text prompts as the guidance to suppress unwanted contents during diffusion sampling.
Inspired by it, we propose to guide the image generation with image prompts
to prevent the exact replication of the target identity $\mathbf{x}_t$ while preserving the corresponding attributes from initial identity.
Specifically, LISG treats $\mathbf{c}_i$ as the initial face condition
relative to $\mathbf{c}_t$ 
and adaptively attenuates initial-conditioned information
where the two conditions strongly disagree.

At timestep $t$, we use the difference between 
the predictions conditioned on the target and initial identities as a proxy for their local disagreement, i.e.,
$\mathbf{d}_t = \epsilon_{\theta }(\mathbf{z}_t, t, \mathbf{c}_t) - \epsilon_{\theta }(\mathbf{z}_t, t, \mathbf{c}_i)$.
When the generation diverges significantly away from the initial identity, 
the scaling factor $\gamma$ creates a dynamic mask to adjust the guidance by masking locations that have the most difference
according to threshold $\tau$.
\small{
\begin{equation}
    \gamma = 
    \begin{cases} 
    \min \left(| \mathbf{d}_t | , 1 \right) & \text{if } \mathbf{d}_t \ge \tau, \\
    0 & \text{otherwise}.
    \end{cases}
\end{equation}
}

Similar to \cite{sld}, 
correction scale is computed as $\mathbf{g}_{\text{cs}}^t = \gamma \odot (\epsilon_{\theta }(\mathbf{z}_t, t, \mathbf{c}_i) -\epsilon_{\theta }(\mathbf{z}_t, t, \mathbf{c}_{\text{null}}))$. 
Then we subtract it from the target guidance $\Delta\epsilon_{\mathrm{tar}}^t$
at locations where the target and initial
predictions strongly disagree. Therefore, the LISG prediction is:

\small{
\begin{equation}
\tilde{\epsilon}_{\theta,\mathrm{LISG}}^t(\mathbf{C})
=
\epsilon_{\mathrm{base}}^t(\mathbf{C})
+
w
\left(
\Delta\epsilon_{\mathrm{tar}}^t
-
\mathbf{g}_{\text{cs}}^t
\right).
\end{equation}
}

Here, $\epsilon_{\mathrm{base}}^t(\mathbf{C})$ provides the
source-anchored base prediction, while
$\Delta\epsilon_{\mathrm{tar}}^t-\mathbf{g}_{\mathrm{cs}}^t$ supplies the
disagreement-corrected target guidance.

\begin{figure}[tb!]
    \centering
    \includegraphics[scale=0.5]{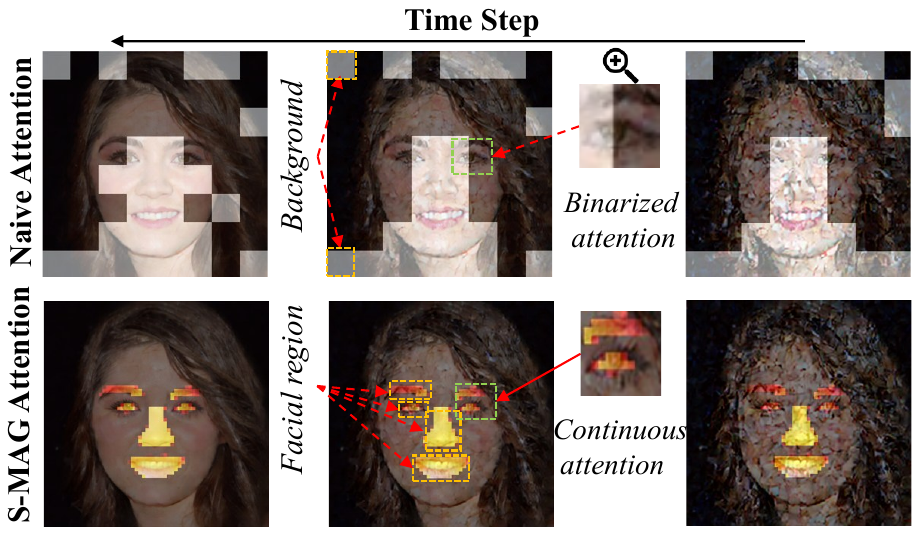}
    \caption{Visualization of degraded latent with overlaid self-attention masks. 
    The first row shows naive SAG masking while the second row shows the S-MAG masking strategy. Brighter color indicates high attention.
    }
    \label{fig:degradation}
\end{figure}

{
\setlength{\tabcolsep}{1mm}
\begin{table*}[ht!]
      \small
      \centering
      \begin{tabular}{c|c|cccc|cccc|c}\toprule[1pt] 
            \textbf{Method} & \textbf{Publication}  & \multicolumn{4}{c}{\textbf{CelebA-HQ}}  & \multicolumn{4}{c|}{\textbf{LADN}}  & \textbf{Average}\\
            &  & IRSE50 & IR152 &FaceNet &MobileFace &   IRSE50 & IR152 &FaceNet &MobileFace  \\\hline
            Clean &  -  & 7.29 &  3.80 & 1.08 & 12.68 & 2.71 & 3.61 & 0.60 & 5.11              & 4.61  \\\hline
            PGD & ICLR 2018 & 36.87 &  20.68 & 1.85 &43.99& 40.09 & 19.59 & 3.82  &41.09       & 25.60  \\
            MI-FGSM & CVPR 2018 &  45.79 &25.03 & 2.58& 45.85 & 48.90& 25.57& 6.31& 45.01      & 30.63  \\
            TI-DIM & CVPR 2019 & 63.63 &36.17 & 15.30& 57.12& 56.36& 34.18 &22.11& 48.30       & 41.64  \\
            TIP-IM & CVPR 2021 & 54.40 & 37.23 & 40.74 & 48.72 & 65.89 & 43.57 & 63.50 & 46.48 & 50.06  \\\hline
    
            Adv-Makeup & IJCAI 2021 & 21.95 &9.48 &1.37 &22.00 &29.64& 10.03& 0.97 &22.38      & 14.72   \\
            AMT-GAN & CVPR 2022 &  76.96 & 35.13 &16.62 &50.71& 89.64& 49.12& 32.13 &72.43     & 52.84  \\
  
            CLIP2Protect &CVPR 2023& 81.10 &48.42 &41.72& 75.26 &91.57 &53.31 &47.91& 79.94    & 64.90   \\
            DiffAM & CVPR 2024 &  92.00& 63.13&64.67& 83.35 & 95.66& 66.75& 65.44& 92.04       & 77.88  \\\hline
  
            DiffProtect &PR2026 &67.75 &60.14 &35.19 &64.33 &54.51 &44.27 &31.33 &50.90             & 51.05   \\
            DiffWeaken &CVPR 2025 &88.87 &67.25 &59.53 & \textbf{91.57} & \textbf{95.78} &70.18 &62.05 & \textbf{98.17} & 79.17\\
            \textit{Ours} & -&  \textbf{94.89} &  \textbf{87.47} & \textbf{79.87} & 74.83 & 93.37&  \textbf{93.67} &  \textbf{77.71} & 65.36 & \textbf{83.39} \\
            \bottomrule[1pt]
      \end{tabular}
      \caption{Evaluations of attack success rate (ASR) for black-box attack. Bold indicates the best results.}\label{tab: ASR Performance} 
      \end{table*}
}

\subsection{Structural Masked Attention Guidance (S-MAG)}
The image generation using LISG, which incorporates two different identities, may potentially generate local facial artifacts when the initial and target faces are substantially dissimilar.
Therefore, inspired by SAG \cite{SAG}, we introduce Structural Masked Attention Guidance (S-MAG) to provide a structure-preserving correction during reverse diffusion. 
Originally, SAG is designed to enhance the image quality in diffusion models without additional training. It relies on model's self-attention map to refine fine-scale details. 
Specifically, SAG's self-attention is masked by the fixed threshold 
to form as a binarized self-attention map. However,
this may include background and treats all selected locations equally, see Figure \ref{fig:degradation}.
In contrast, S-MAG retains a continuous attention map and constrains it using a soft facial mask extracted from the initial face image. This design provides spatially varying degradation weights and restricts structural correction to facial regions. For UNet self-attention probabilities at denoising timestep $t$,
$\mathbf{A}_t \in
\mathbb{R}^{N_h \times N_q \times N_k}$. We aggregate the attention weights over
heads and query positions:
\begin{equation}
\mathbf{S}_{\mathrm{attn}}^t
=
\frac{1}{N_h}
\sum_{h=1}^{N_h}
\sum_{q=1}^{N_q}
\mathbf{A}_t^{h,q,:},
\end{equation}

where $N_h$, $N_q$, and $N_k$ denote the numbers of heads, query positions,
and key positions, respectively.

The aggregated saliency map 
is then reshaped and normalized to obtain a continuous masked self-attention map $\mathbf{M}_{\mathrm{attn}}^t \in [0,1]^{h \times w}$.
Different from the binary mask employed in SAG, $\mathbf{M}_{\mathrm{attn}}^t$ retains the relative attention strength of each spatial location.

\textbf{Facial Mask Degradation.} 
Following the blur-guidance mechanism in \cite{SAG}, 
we further constrain the continuous attention map using a soft facial mask
$\mathbf{M}_f\in[0,1]^{h\times w}$ of initial face image
$\mathbf{x}_i$.

To apply the mask-guided degradation, we first recover the clean latent associated with the current noisy latent $\mathbf{z}_t$. Using the noise prediction conditioned on initial identity $\epsilon_{\theta}(\mathbf{z}_t,t,\mathbf{c}_i)$, the estimated clean latent is
$\tilde{\mathbf{z}}_0^t =
\bigl(\mathbf{z}_t-\sqrt{1-\bar{\alpha}_t}\,
\epsilon_{\theta}(\mathbf{z}_t,t,\mathbf{c}_i)\bigr)
/\sqrt{\bar{\alpha}_t}$,
where $\bar{\alpha}_t$ denotes the cumulative noise-scheduling coefficient.
Therefore, the degraded clean latent $\hat{\mathbf{z}}_0^t$ is obtained by applying a Gaussian blur operation
$\mathcal{G}$:
\small{
\begin{equation}
    \hat{\mathbf{z}}_0^t = 
    \mathcal{G}(\tilde{\mathbf{z}}_0^t) \odot \mathbf{M}_f \odot \mathbf{M}_{\text{attn}}^t + \tilde{\mathbf{z}}_0^t \odot (1 - \mathbf{M}_f \odot \mathbf{M}_{\text{attn}}^t),
\end{equation}
}
where $\odot$ denotes element-wise multiplication.

To match the current diffusion noise level, $\hat{\mathbf{z}}_0^t$ is then re-noised to timestep $t$ for next step. 

\textbf{Structure Correction.} The re-noised degraded latent $\hat{\mathbf{z}}_t$ is processed by the UNet with the initial condition $\mathbf{c}_i$.

By subtracting noise predictions between clean latent and degraded latents, the S-MAG guidance is formulated as:

\begin{equation}
\mathbf{g}_{\mathrm{S\text{-}MAG}}^t
=
\alpha
\left[
\epsilon_{\theta}(\mathbf{z}_t,t,\mathbf{c}_i)
-
\epsilon_{\theta}(\hat{\mathbf{z}}_t,t,\mathbf{c}_i)
\right],
\end{equation}

where $\alpha$ denotes the S-MAG scale. 
This term measures the sensitivity of the noise prediction conditioned on initial identity to degradation of local facial structures. 

By integrating LISG and S-MAG, the unified noise prediction can be rewritten as follows: 

\begin{equation}
\tilde{\epsilon}_{\theta}^t(\mathbf{C})
=
\tilde{\epsilon}_{\theta,\mathrm{LISG}}^t(\mathbf{C})
+
\mathbf{g}_{\mathrm{S\text{-}MAG}}^t.
\end{equation}

\section{Experiments}
\label{sec:experi}

\subsection{Experimental Settings} 
\textbf{Datasets.} 
To validate the effectiveness of protection, 
we select CelebA-HQ \cite{CelebA-HQ} and LADN \cite{LADN} datasets for evaluation by following 
AMT-GAN \cite{AMT-GAN}.
CelebA-HQ is a high-resolution variant of the CelebA dataset.
Following \cite{AMT-GAN}, a subset of 1000 images is selected for testing, representing distinct identities. 
The LADN dataset consists of 333 non-makeup and 302 makeup images, we select 332 non-makeup images for testing as in \cite{AMT-GAN}. 
All selected images in both CelebA-HQ and LADN testing datasets are divided into four groups, each corresponding to
a specific target identity. 
Images in the same group have the same target identity to impersonate via protection methods, and four target identities are provided by \cite{Adv-Makeup}.

\textbf{Target Models.} 
We conduct experiments
with four widely-used FR models as evaluation models, including IRSE50 \cite{IR_SE},
IR152 \cite{IR152}, FaceNet \cite{FaceNet} and MobileFace \cite{mobilefacenets} to evaluate the protection performance. 
In addition, we also evaluate performance on commercial FR APIs, e.g., Face$++$ \cite{faceplusplus_compare}
and Tencent \cite{tencent_facerecognition}.

\textbf{Benchmarks.}
We conduct comparisons with multiple benchmarks, including PGD \cite{PGD}, MI-FGSM \cite{MI-FGSM}, TI-DIM \cite{TI-DIM}, 
TIP-IM \cite{TIP-IM}, Adv-Makeup \cite{Adv-Makeup},
AMT-GAN \cite{AMT-GAN}, CLIP2Protect \cite{clip2protect}, DiffAM \cite{DiffAM}, 
DiffProtect \cite{DiffProtect} and DiffWeaken \cite{DiffWeaken}.
PGD, MI-FGSM, TI-DIM and TIP-IM are typical noise-based methods, while
Adv-Makeup, AMT-GAN, CLIP2Protect and DiffAM are
makeup-based methods that exploit makeup transfer to generate protected face images.
DiffProtect and DiffWeaken are diffusion-based methods. The \textit{clean} case indicates the performance when no protection methods are applied.

\textbf{Evaluation.} 
Following \cite{DiffAM}, we use attack success rate (ASR) to evaluate the effectiveness of privacy protection. 
When calculating the ASR, we set False Acceptance Rate (FAR) at 0.01 for each FR model.
Same as in \cite{AMT-GAN}, each face image is preprocessed before feature extraction by FR models during evaluation. 
In addition, we also use FID, PSNR and SSIM to evaluate the image quality of protected face images.

\textbf{Implementation Details.}
We employ \textit{Realistic Vision V4.0} (a fine-tuned SD v1.5) \cite{ipadapter}
as the base diffusion model, with image encoder of IP-Adapter-FaceID (IPA-FaceID) for ID encoding. The initial face mask is extracted by FaRL face-parsing model \cite{facer}. 
All experiments are conducted on a Tesla V100 GPU with 32 GB memory using PyTorch framework. 
We set I2I strength $\lambda$ to 0.27, guidance scale $w$ to 3.5, threshold $\tau$ to 0.5, $\alpha$ to 0.2. Based on our observation, $\tau$ value does not largely affect model performance while $\alpha$ should be set from 0.1 to 0.6 as large value introducing artifacts. We further elaborate the impact of $\lambda$ and $w$ in ablation study.  

\begin{figure*}[t!]
      \centering
      \includegraphics[scale=0.95]{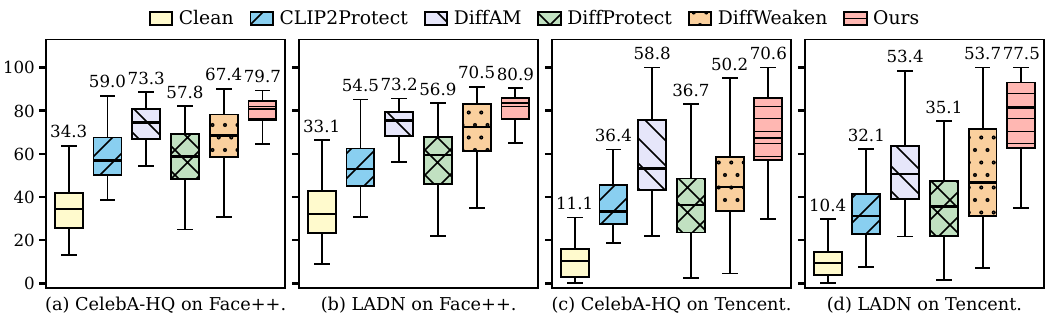}
      \caption{The confidence scores (higher is better) returned by commercial APIs, Face$++$ and Tencent. 
      }
      \label{fig:faceplusplus}
\end{figure*}

\subsection{Effectiveness of Facial Privacy Protection}

\textbf{Black-box Attack.}
For the evaluation of black-box attacks,
Table \ref{tab: ASR Performance} reports quantitative results of attacks against 
four popular FR models on the CelebA-HQ and LADN datasets.  
The performance of targeted attacks against four target identities \cite{AMT-GAN} is evaluated. 
The average ASRs of InstantProtect are approximately $5.5\%$ and $4.2\%$ higher than ASRs of the SOTA method based on makeup, e.g., 
DiffAM, and the diffusion-based method, e.g., DiffWeaken, respectively.  
Furthermore, InstantProtect maintains a high effectiveness on FaceNet, a model that proves difficult to compromise using other protection methods. 
These results indicate that InstantProtect exhibits strong black-box transferability. 

\textbf{Protection Against Commercial APIs.}
To simulate real-world situations, 
we compare the protection performance using Face$++$ and Tencent, 
two commercial FR APIs, as shown in Figure \ref{fig:faceplusplus}. 
We randomly select 100 images from the CelebA-HQ and LADN for protection and record the confidence scores given by the APIs. 
The scores range from 0 to 100, with higher values suggesting a closer match between the protected image and the target identity.
InstantProtect achieves the highest average scores on both APIs across datasets. 
Moreover, InstantProtect maintains high stability, especially on Face$++$.
Overall, InstantProtect shows a strong capability to protect against real-world commercial FRs.

\begin{table}[tb!]
        \small
        \centering
        \begin{tabular}{c|c|c|c}\toprule[1pt]
                  \textbf{Method} & \textbf{FID}  $\downarrow$  & \textbf{PSNR}  $\uparrow$  & \textbf{SSIM} $\uparrow$ \\\hline
                  Adv-Makeup   &\textbf{4.2282}  &\textbf{34.5152} & \textbf{0.9850}  \\
                  AMT-GAN      &34.4405 &19.5045 & 0.7873\\
                  CLIP2Protect &37.1172 &19.3537 & 0.6025\\
                  DiffAM       &26.1015 &20.5260 & 0.8861 \\\hline
                  DiffProtect  &28.2912 &24.2070 & 0.8785\\
                  DiffWeaken   &15.3212 &27.7223 & 0.8393 \\\hline
                  \textit{Ours} &19.5533 &25.0647 & 0.8056  \\\bottomrule[1pt]
            \end{tabular}
    \caption{Quantitative evaluations of image quality.}\label{tab: image quality} 
\end{table}

\begin{table}[tb!]
      \small
      \centering
      \begin{tabular}{lcc}
      \toprule
      \textbf{Method} & \textbf{DeepFace PR (\%) $\uparrow$} & \textbf{FS-VFM PR (\%) $\uparrow$} \\
      \midrule 
      CLIP2Protect       & 82.15 & 71.41 \\
      DiffAM             & 87.17 & 35.67 \\
      DiffProtect        & 89.25 & 83.97 \\
      DiffWeaken         & 75.40 & 77.43 \\\hline
      \textit{Ours}      & \textbf{94.60} & \textbf{87.26} \\ 
      \bottomrule
      \end{tabular}
      \caption{Comparison of passing rates against FAS systems on CelebA-HQ dataset. 
      % Higher values indicate better realness.
      }
      \label{tab:liveness_results}
\end{table}

\begin{figure}[tb!]
      \centering
      \includegraphics[scale=0.9]{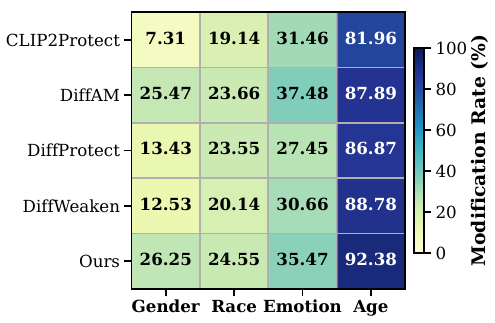}
      \caption{Comparison of soft-biometric attribute protection. Higher modification rates indicate stronger protection.}
      \label{fig:soft-biometric protection}
\end{figure}

\begin{figure*}[tb!]
    \centering
    \includegraphics[scale=0.35]{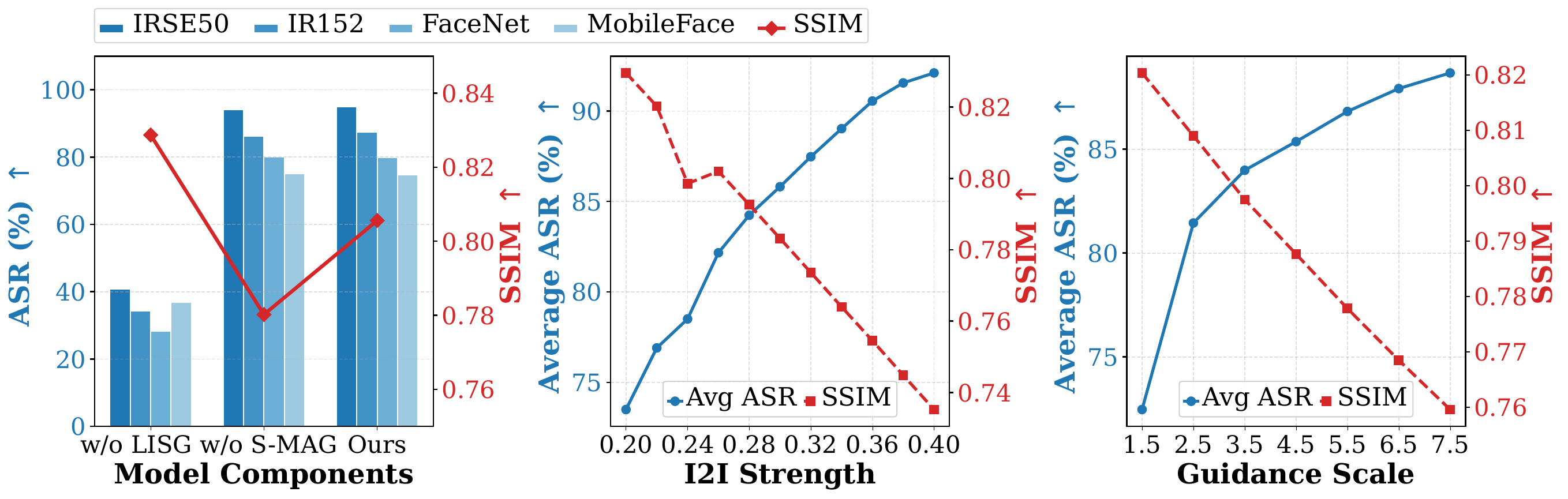}
    \caption{Ablation study on the trade-off between protection and image quality (SSIM). (Left) Impact of individual model components. (Middle) Influence of the I2I strength. (Right) Influence of the guidance scale.}
    \label{fig:ablation_all}
\end{figure*}

\begin{figure}[tb!]
    \centering
    \includegraphics[scale=0.875]{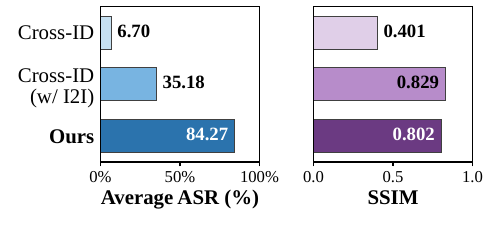}
     \caption{Ablation of identity-anchored
latent initialization. Cross-ID denotes the task-adapted IPA-FaceID. 
}
\label{fig:ablation_ipaface_baseline}
\end{figure}

\subsection{Image Realism and Source-Content Preservation}
To assess the image quality of generated images, 
quantitative comparisons are performed, see in Table \ref{tab: image quality}. The average results on both CelebA-HQ and LADN datasets are reported.
Adv-Makeup is the most effective makeup-based method, as it applies makeup only to the eye area. 
However, the obvious drawback is the substantially low ASR.
InstantProtect shows lower SSIM than DiffAM, DiffProtect and DiffWeaken, but it obtains the third-best result in FID. 
These results indicate that InstantProtect maintains competitive
distribution-level realism, but introduces certain source-specific
structural changes. This observation reflects a trade-off between targeted identity shifting
and source-content preservation.

\subsection{Face PAD Acceptance Evaluation}
Modern FR systems universally incorporate Presentation Attack Detection (PAD) as a pre-processing gate. 
If the generated image triggers anti-spoofing alarms (flagged as a ``print attack'', ``replay'', or ``mask''), 
it will be rejected before recognition even occurs \cite{PAD_det}. 
Privacy protection becomes useless when image cannot serve as a functional substitute for the target face in authentication systems, 
social media, or identity documents.
In our work, we also conduct experiments to measure the passing rate of the protected images against 
Face Anti-spoofing (FAS) by using pre-trained models from DeepFace \cite{deepface} and FS-VFM \cite{fsfm}.
As shown in Table \ref{tab:liveness_results}, InstantProtect achieves 94.60\% and 87.26\% 
passing rate against DeepFace and FS-VFM,
significantly outperforming other protection methods. 
This performance validates the effectiveness of InstantProtect in generating photorealistic faces that preserve natural liveness cues critical for PAD systems.

\subsection{Soft Biometrics Protection}
Despite protecting facial privacy from unauthorized FRs, 
user privacy may still be compromised through soft-biometric attributes such as age, gender, race, emotion. These attributes may reveal sensitive personal information, 
potentially leading to profiling, discrimination, or other privacy violations \cite{mirjalili2017soft}.
Therefore, it is crucial to protect underlying soft-biometric information of face image from being extracted by facial analysis systems without consent.
In our work, we conduct experiments using facial analysis tools in \cite{deepface} to extract soft-biometric information
and then measure the modification rate on protected face images generated by different protection methods. 
Specifically, we calculate the percentage changes against the original attributes on CelebA-HQ dataset.
As shown in Figure \ref{fig:soft-biometric protection}, age has significantly high modification rate compared with other attributes.
CLIP2Protect achieves the lowest protection on gender, race, and age.
InstantProtect maintains overall high privacy protection across different attributes.

\section{Ablation Study and Analysis}\label{sec:ablation}

\textbf{Component Analysis.}
To showcase the individual contribution of LISG and S-MAG,
we conduct experiments to generate images based on CelebA-HQ. As shown in Figure \ref{fig:ablation_all}, 
only using S-MAG (w/o LISG) greatly reduces ASR  compared with only using LISG (w/o S-MAG), demonstrating that LISG is the primary component responsible for target-identity shifting. In contrast, removing S-MAG maintains a comparable ASR but decreases SSIM from 0.8056 to 0.7802.
By combining both components, 
we can find a better trade-off between ASR and SSIM performance.

\textbf{Impact of Hyperparameters.}
To investigate the influence of I2I strength parameter $\lambda$,
we generate images with different strength values on CelebA-HQ using the same seed for each run.
As shown in Figure \ref{fig:ablation_all}, we show the trend of ASR and SSIM.
Due to the target image prompt condition $\mathbf{c}_t$, 
InstantProtect can still achieve an ASR above 70\% even with a small strength (0.2).
Furthermore, using smaller strength requires fewer inference steps for complete image generation. 
Additionally, we also evaluate model with different guidance scales $w$. As 
$\Delta\epsilon_{\mathrm{tar}}^t$
enhances target identity shifting, a small guidance scale is sufficient to achieve high ASR.  

\textbf{Effect of Identity-Anchored Initialization.}
To attribute performance gain from base generative model and identity-anchored initialization,
we adapt original IPA-FaceID to evaluate raw performance, i.e., the source image is fed to the CLIP image branch, while the face embedding is extracted from the
target image. The first configuration starts generation from random Gaussian noise. The second configuration initializes reverse diffusion from a partially noised source latent. As shown in Figure \ref{fig:ablation_ipaface_baseline}, naive cross-identity IPA-FaceID conditioning alone yields the poorest performance on CelebA-HQ. Adding I2I initialization increases the average ASR to 35.18\% and improves SSIM to 0.829, demonstrating its importance in establishing spatial and appearance correspondence.

\begin{table}[tb!]
    \small
    \centering
    \begin{tabular}{l|c}
    \toprule[1pt]
    \textbf{Method}    & \textbf{Time (Seconds) $\downarrow$}  \\ \hline
    CLIP2Protect       & 35.62 \\
    DiffAM             & 3.50 \\
    DiffProtect        & 43.61 \\
    DiffWeaken         & 31.63 \\\hline
    \textit{Ours}      & \textbf{3.25} \\ \bottomrule[1pt]
    \end{tabular}
     \caption{Runtime comparison.}
    \label{tab:runtime}
\end{table}

\textbf{Efficiency Analysis.}
Inference speed is another crucial factor for practical use and large-scale deployment. We measure the runtime on a single GPU 
by averaging generation time over 100 images for each method. 
As shown in Table \ref{tab:runtime}, DiffProtect, CLIP2Protect, and DiffWeaken require more than 30 seconds to generate a single image, while DiffAM and our method are significantly faster, i.e., generating an image in under 4 seconds.  
However, DiffAM requires retraining the entire model for every new identity.

\textbf{Large-scale Deployment on Various Target Images.}
Due to the expensive per-target optimization or retraining required by previous methods, existing works mainly evaluate performance on only \textbf{four} target images. In contrast, we demonstrate the zero-shot efficiency of InstantProtect by conducting a large-scale evaluation using 2000 identities from the FFHQ \cite{FFHQ} dataset (\textbf{1000} initial-target pairs). Under an I2I strength of $0.27$, InstantProtect achieves an average ASR of 92.08\% at $\text{FAR}=0.1$ and 76.58\% at $\text{FAR}=0.01$, while maintaining visual quality with an SSIM of 0.7165. We note that FFHQ contains a diverse data distribution in head poses, age groups compared to CelebA-HQ, where minor spatial adjustments naturally lead to a lower baseline SSIM.

\section{Conclusion}
\label{sec:conclusion}

This paper introduces InstantProtect, 
a zero-shot diffusion framework for targeted facial privacy protection. 
We propose two complementary guidance mechanisms: Latent ID-Shifting Guidance, which dynamically balances identity transfer, 
and Structural Masked Attention Guidance, 
which enforces geometric consistency of initial facial structure. 
By anchoring the diffusion process to the initial identity,
InstantProtect can generate protected images without updating the pre-trained diffusion model.
Comprehensive evaluations demonstrate that InstantProtect effectively protects facial privacy while preserving image quality and enabling fast inference.

\bibliography{aaai2027}


\end{document}